\documentclass[lettersize,journal]{IEEEtran}
\usepackage{amsmath,amsfonts}
\usepackage{algorithm}
\usepackage{mathtools}
\usepackage{algpseudocode}
\usepackage{float}
\usepackage{xcolor}
\usepackage{array}
\usepackage[caption=false,font=normalsize,labelfont=sf,textfont=sf]{subfig}
\usepackage{textcomp}
\usepackage{stfloats}
\usepackage{url}
\usepackage{verbatim}
\usepackage{graphicx}
\usepackage{cite}
\usepackage{booktabs}
\usepackage{hyperref}
\usepackage{cleveref}
\usepackage{multirow}
\usepackage{amssymb}
\usepackage{amsthm}
\theoremstyle{plain}
\newtheorem{theorem}{Theorem}

\newtheorem{lemma}[theorem]{Lemma}

\theoremstyle{definition}

\newtheorem{example}[theorem]{Example}

\theoremstyle{remark}

\newcommand{\HS}{\mathrm{HS}}

\newcommand{\cK}{\mathcal K}

\newcommand{\cH}{\mathcal H}

\newcommand{\cU}{\mathcal U}
\newcommand{\cX}{\mathcal X}

\DeclareMathOperator*{\argmin}{arg\,min}

\usepackage{capt-of}
\newif\ifanonymous \anonymousfalse

\begin{document}

\title{Interpretable and Efficient Equivariant State Representations for Locomotion Policies}

\ifanonymous
\author{Anonymous Authors}
\else
\author{Evelyn D'Elia, Luc Brogat-Motte, Edoardo Caldarelli, Giulio Turrisi, Claudio Semini, Lorenzo Rosasco
\thanks{E. D'Elia, L. Brogat-Motte, E. Caldarelli, and L. Rosasco are with the SAIL
research unit, Istituto Italiano di Tecnologia (IIT), 16163 Genoa, Italy.
G. Turrisi and C. Semini are with the Dynamic Legged Systems Lab, IIT, 16163 Genoa,
Italy. E. D'Elia is also with the Machine Learning and Optimisation group, University of
Manchester, M13 9PL Manchester, U.K. L. Rosasco is also with the MaLGa Center, DIBRIS,
University of Genoa, Genoa, Italy
(e-mail: \{evelyn.delia, luc.brogatmotte, edoardo.caldarelli, giulio.turrisi,
claudio.semini\}@iit.it; lorenzo.rosasco@unige.it).}
\thanks{E. C. acknowledges support from COST Action InterCoML (CA24136).}
\thanks{L. R. acknowledges the financial support of the European Commission (Horizon Europe grant ELIAS 101120237), and the Ministry of Education, University and Research (FARE grant ML4IP R205T7J2KP).}}



\markboth{Preprint. Under review.}{Preprint. Under review.}

\fi

\IEEEaftertitletext{%
\vspace{-0.8cm}
  \centering
  \includegraphics[width=\textwidth]{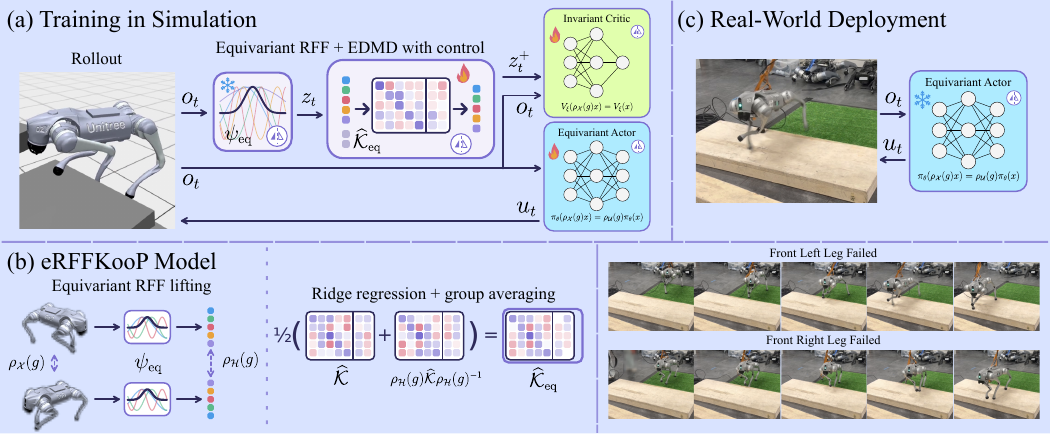}
  \captionof{figure}{Diagram of our approach, which incorporates $\mathbb G$-equivariant actor and Koopman prediction, $\mathbb G$-invariant critic, and online Koopman model updates.}
  \label{fig:diagram}
  \vspace{0.3cm}}

\maketitle

\begin{abstract}
Reinforcement learning (RL) is a powerful tool for legged robot control, but suffers from a limited ability to generalize to task variations and a need for large amounts of data to achieve acceptable performance. Contemporary attempts to address these concerns often add extra complexity to the RL algorithm, which increases training time. In this work, we propose eRFFKooP, which employs fixed equivariant random Fourier features and closed-form Koopman approximation to reduce the number of samples and time required to train a successful policy. We accompany this framework with theoretical bounds on the Koopman operator approximation from finite samples, showing how equivariance can improve the data-efficiency of Koopman estimation.
Our RL pipeline uses the equivariant state prediction provided by the Koopman model as privileged information, and enforces symmetry constraints on the actor and critic networks, yielding a well-informed, symmetric policy, while the learned Koopman model decomposes into
interpretable symmetric and antisymmetric modes. eRFFKooP is validated on two different quadruped robots and four challenging locomotion tasks, one of which is deployed on the real Go2 robot. Results show zero-shot transfer to mirrored tasks, convergence to most reward thresholds in fewer iterations than equivariant baselines, and 11\% less training time on a bipedal balancing task than a Koopman autoencoder method. Project page: \url{https://erffkoop.github.io}
\end{abstract}

\begin{IEEEkeywords}
Reinforcement learning, Koopman operator learning, morphological symmetries
\end{IEEEkeywords}

\section{Introduction}

Designing control policies for legged robot locomotion is a crucial yet notoriously challenging task due to the complexity of the system and task dynamics. Historically, roboticists have relied on \emph{model-based control methods}. This type of method uses known information about system dynamics to construct a complete or partial system model. In legged robotics, using a complete model traditionally requires significant manual design and heavy computation. Due to this, many researchers use reduced or simplified models of the center of mass~\cite{Kajita, Englsberger2015} or centroidal dynamics~\cite{Kuindersma2015}. While simplified models can be very useful, they sacrifice physical fidelity.

On the other hand, \emph{model-free methods} are desirable precisely because there is no need to evaluate a model. In the last several years, the robotics field has widely adopted model-free reinforcement learning (RL), and it has been shown to be an effective way to generate a policy for a given training task \cite{Hwangbo2019}. However, to achieve success, these model-free methods rely on additional strategies such as privileged critic observations \cite{Lee2020} or motion priors \cite{BinPeng2020}. These additions are effective, but add computational overhead. Aside from this issue, without a model the policy requires more data to learn, is less robust to task changes, and may be suboptimal.

An increasingly popular alternative is to merge model-based methods with RL so as to have the best of both worlds. Proposed approaches incorporate relevant priors and system models to boost training efficiency and quality. 

One example of a useful prior for robotics is information about symmetries that the system possesses. One means to apply this for robot RL is via data augmentation~\cite{Mittal2024, Su2024}, however this increases training time.
Another strategy is designing the architecture itself with symmetry constraints~\cite{Weiler2023, Gerken2023, deHaan2024}, which does not increase the amount of data but does limit the search space of the policy. Specifically, ~\cite{Su2024} uses built-in symmetry constraints to produce an equivariant policy. 

In order to facilitate the incorporation of model-based priors in RL pipelines, such models need to be efficient to construct, while being general enough to capture the nonlinearities of the system, overcoming the limitations of the aforementioned manual or simplified design strategies. One state-of-the-art way to achieve this goal is by using  \emph{Koopman operator learning} \cite{Koopman1931}. Koopman theory suggests the existence of an infinite-dimensional linear operator which represents the evolution of a nonlinear system. Common data-driven Koopman approximation methods, the so-called \emph{dynamic mode decomposition} (DMD) \cite{Tu2014} and its variants\cite{Williams2015, Proctor2016}, utilize kernel ridge regression (KRR) in a higher-dimensional lifted space. An alternative in the age of deep learning is the Koopman autoencoder \cite{Lusch2018}. It has been shown that Koopman-based models can be effectively used to control nonlinear systems efficiently~\cite{Korda2018,haggerty2023control,caldarelli2026dynamic}. 

Koopman theory for controlled systems lends itself to the RL problem of learning a policy. To that end some recent works embed the Koopman prediction into the value function \cite{Rozwood2023}, while others either leverage the Koopman operator as world model \cite{novelli2024operator}, or learn the policy directly in the Koopman-lifted space \cite{Cozma2025, Zhang2026}. These RL approaches show improved policy performance only for low-dimensional, simulated benchmark systems and have not been validated for complex, nonlinear systems such as that considered for the legged robot locomotion problem. 

The linear structure of the Koopman operator makes it a desirable means of incorporating symmetry priors: $\mathbb G$-equivariance becomes a constraint on a matrix. 
In this way, not only is the RL optimization problem rendered more data-efficient, but the estimation of the Koopman dynamics as well. 

In this work, we theoretically characterize the effect of equivariance on the convergence of a Koopman model approximation.
Several components of this problem have been studied separately.
Finite-sample bounds for Hilbert-valued KRR are available for separable
operator-valued kernels \cite{ciliberto2020general}, while equivariant
vector-valued kernels have been constructed more generally
\cite{Reisert2007,misof2024equivariant}. Symmetry-dependent
improvements in statistical rates and constants have been quantified for
scalar invariant KRR \cite{tahmasebi2023exact}, equivariant linear
regression \cite{elesedy2021provably}, invariant random-feature and kernel
methods \cite{mroueh2015learning,mei2021learning,bietti2106sample},
approximate equivariance \cite{petrache2023approximation}, and equivariant
representation learning \cite{ordonez2025representation}. Kernel-based
Koopman estimation has also been studied from a finite-sample perspective
\cite{hertel2026koopman}. In this work, we provide a
finite-sample theory for regularized least-squares estimation in an
equivariant Hilbert-valued \emph{reproducing kernel Hilbert space} \cite{aronszajn1950theory}, considering  a nontrivial group action on the
output space.

Given these theoretical guarantees for equivariant Koopman approximations, a small body of works integrate symmetry information and Koopman theory in RL frameworks. One such approach uses group-transformed Koopman states as a data-augmentation technique \cite{Weissenbacher2022}. Another method learns an equivariant Koopman autoencoder, similar to that proposed in \cite{Apraez2024}, online and uses the lifted state prediction as supplemental input for computing the value \cite{Delia2026}. However, data augmentation and autoencoder learning are computationally expensive. 

We introduce \emph{Equivariant Koopman Predictions with Random Fourier Features (eRFFKooP)}, an approach which computes an equivariant Koopman model in a computationally efficient way, and uses it to guide the critic toward a more successful policy. We achieve efficiency gains by choosing random Fourier features (RFFs) \cite{Rahimi2007} as a lifting function, and Extended DMD (EDMD) with control to approximate the Koopman model using RL rollout data that is updated throughout training, thus avoiding the costly network training associated with an autoencoder. Within this framework, we ensure that equivariance is maintained, thus producing an equivariant Koopman prediction to inform the value function learning within the actor-critic RL framework. In detail, we introduce the following contributions:
\begin{itemize}
    \item eRFFKooP, a \emph{lightweight, equivariant Koopman model} with fixed RFF lifting function and closed-form regression using the same data the RL is trained on.
    \item \emph{Finite-sample guarantees} showing how equivariance can improve the sample efficiency of the controlled Koopman approximation.
    \item An \emph{interpretable Koopman model} with strictly symmetric or antisymmetric modes which decay slower than those learned with a comparable autoencoder method.
    \item \emph{Empirical results} on two quadruped robots and four tasks, including
    deployment on the Go2 robot (\Cref{fig:diagram}), showing that eRFFKooP reaches most reward thresholds in fewer iterations than equivariant baselines, requires less training time (11\% for a representative bipedal task) than a Koopman autoencoder method, and generalizes to mirrored tasks unseen during training.
\end{itemize}
Overall, we show that eRFFKooP achieves competitive performance with lower training cost.
\paragraph*{Outline} The structure of the paper is as follows: \Cref{sec:background} reports useful background on model-free RL, symmetries and Koopman operator learning. \Cref{sec:methods} describes our proposed pipeline, and \Cref{sec:theory} presents the theoretical guarantees for Koopman operator learning with equivariance constraints. \Cref{sec:setup} describes the setup used in our experiments, whose results are reported in \Cref{sec:results}. Lastly, the conclusions are reported in \Cref{sec:conclusion}.

\section{Background}
\label{sec:background}
In this section we introduce the control problem of interest, the prior information we supply to the control algorithm (symmetries and Koopman operator-based predictions of the robot's dynamics), and the specific RL algorithm on which our control pipeline is based (actor-critic RL).
\subsection{Markov Decision Processes and Reinforcement Learning}
The probabilistic evolution of the controlled robot system can be modeled as a Markov Decision Process (MDP). 
An MDP is represented by the tuple $(\mathcal X, \mathcal U,  P, r, \gamma)$ where $\cX\subseteq \mathbb R^d$ is the state space, $\cU \subseteq \mathbb R^p$ is the action space, $ P : \mathcal X \times \mathcal U \times \mathcal X \mapsto [0, 1]$ is the transition probability, $r: \mathcal X \times \mathcal U \times \mathcal X \mapsto \mathbb R_{\geq 0}$
is the reward function, and $\gamma \in [0, 1]$ is the discount factor. The goal of controlling the robot translates to finding a policy $\pi^*:\cX\to\cU$ which maximizes the value function $V_\pi:\cX\to \mathbb R_{\geq 0} $ defined by the Bellman equation:
\begin{equation}
    V_{\pi}(x) = \sum_{x' \in \mathcal X}  P(x'|x, \pi(x)) \left[r(x, \pi(x), x') + \gamma V_{\pi}(x')\right].
    \label{eq:value}
\end{equation}
\subsubsection{Actor-Critic RL}
In this work, the maximization of the value function in \eqref{eq:value} is achieved by means of an actor-critic RL method. In this class of algorithms, we jointly optimize an approximation of the state-value function $V_{\xi}(x)$ (the critic) as well as of the policy $\pi_{\theta}(u | x)$ (the actor). The parameters of the actor $\theta$ and the critic $\xi$ are updated by alternate optimization. Specifically, the critic is used to update the policy parameters via policy gradient ascent, such that the objective function $J(\pi({\theta}))=\sum_{t=0}^\infty \gamma^t \mathbb E[r(x, \pi(x), x')]$ is maximized according to the formula
\begin{equation}
    \nabla_{\theta} J(\pi_{\theta}) = \sum_{x \in \mathcal X} p^{\pi_{\theta}}(x) \sum_{u \in \mathcal U} \pi_{\theta}(u | x) \nabla_{\theta} \log \pi_{\theta}(u | x) \hat A(x, u),
    \label{eq:policy_gradient}
\end{equation}
where $p^{\pi_{\theta}}(x)$ is the state distribution under the policy $\pi_{\theta}$ and the advantage estimator $\hat A \coloneq \hat A(x,u)$ is calculated with generalized advantage estimation (GAE) \cite{Schulman2016GAE}. Given the single-step temporal difference (TD) error, 
\begin{equation}
    \delta_t = r_t + \gamma V_{\xi}(x_t^+) - V_{\xi}(x_t),
    \label{eq:td_error}
\end{equation}
the advantage is computed as
\begin{equation}
\hat A_t = \sum_{l=0}^{T-t-1} (\gamma\lambda_{\mathrm{GAE}})^l \delta_{t+l},
\label{eq:gae}
\end{equation}
where $T$ is the rollout length and $\lambda_{\mathrm{GAE}}\in[0,1]$ is a hyperparameter; setting $\lambda_{\mathrm{GAE}}=0$ recovers \eqref{eq:td_error}, and $\lambda_{\mathrm{GAE}}=1$ the Monte Carlo return minus the baseline. The critic is trained to predict the return $\hat R_t \coloneq \hat A_t + V_{\xi}(x_t)$ by minimizing the mean squared error $\mathbb E[(V_{\xi}(x_t)-\hat R_t)^2]$. Both the actor and critic are generally represented as neural networks where the parameters are the network weights and biases.

\subsection{Morphological Symmetries}
\label{sec:morph_symms}
Legged robots can generally be regarded as rigid bodies, which allows us to consider their motion in the context of rigid body dynamics. Structural symmetries in rigid bodies allow symmetric configurations to be achieved simply by performing spatial transformations such as rotations or translations \cite{Ordonez2025}.

The most obvious example of a morphological symmetry in legged robots, and also the case that we consider in this work, is that of sagittal symmetry. This is the spatial reflection over the center plane of the body, such that a mirrored pose can be achieved simply by switching the left and right side joint positions. In group theory, $g \in \mathbb G$ is a group element, or transformation, within a group representation. In particular, $\mathbb C_2 = \{ e, g_s | g_s^2 = e\}$ is a reflection group, containing the identity $e$ and reflection $g_s$ transformations.

A symmetry transformation acting on a point $x \in \mathcal X$ can be expressed as a matrix-vector multiplication with $\rho_{\mathcal X}(g) x \in \mathcal X$, where $\rho_{\mathcal X}(g)$ is the matrix representation of a group action $g$ acting on the space $\mathcal X$. A function map $f$ is considered \emph{group invariant}, or \emph{$\mathbb G$-invariant}, if its output does not change under any transformation of the input, i.e., $
f(\rho_{\mathcal X}(g) x) = f(x), \; \forall g \in \mathbb G$. It is \emph{$\mathbb G$-equivariant} if evaluating $f$ for the group-transformed input yields the same result as applying that group transformation to the output, i.e., $
f(\rho_{\mathcal X}(g) x) = \rho_{\mathcal Y}(g) f(x), \; \forall g \in \mathbb G$.

For the MDP considered in RL, given the state space $\mathcal X$ and the action space $\mathcal U$, we can define the state and action group representations $\rho_{\mathcal X}$ and $\rho_{\mathcal U}$ given the morphological symmetries of the system. Using this formulation, the policy $\pi : \mathcal X \mapsto \mathcal U$ is constrained to be $\mathbb G$-equivariant and the reward function $r : \mathcal X \times \mathcal U \mapsto \mathbb R$ is constrained to be $\mathbb G$-invariant. 
Thus, the value function $V_{\pi} : \mathcal X \mapsto \mathbb R$ is also $\mathbb G$-invariant \cite{Ordonez2025}.

\subsubsection{Equivariant Functions}
\label{sec:group_avg}
Given a function $f(x)$, it is possible to average its output over the elements of the group $g \in \mathbb G$, in order to render it equivariant:
\begin{equation}
    \widehat{f}_{\mathrm{eq}}(x)=\frac{1}{|\mathbb G|}\sum_{g \in \mathbb G} \rho_{\mathcal Y}(g) f(\rho_{\mathcal X}(g)^{-1}x),
    \label{eq:group_avg}
\end{equation}
where $\mathcal X$ and $\mathcal Y$ are the input space and output space of $f$, respectively.

\subsection{Koopman Operator Learning and Random Features}
Robots often exhibit highly nonlinear dynamics. The Koopman operator formalism has emerged as a tool to retrieve a global linearization of such dynamics, that can be employed for complex control tasks \cite{bevanda2021koopman}. 

The Koopman operator was originally introduced for unforced systems \cite{Koopman1931}. Such systems may follow a stochastic transition model of the form
$
    x_t^+\sim P(\cdot\ |\ x_t).
$
Given a possibly infinite-dimensional Hilbert feature space $\mathcal H$, we can firstly transform the state $x$ of the system by means of a nonlinear lifting map $x\mapsto \psi(x)$, such that $\psi(x) \in\cH$.
The Koopman operator $\cK:\cH\to \cH$ evolves the expected transformed state over time as
\begin{equation}
  \cK \psi(x_t)= \mathbb E[\psi(x_t^+)\ |\ x_t].\label{eq:koopman_def_unforced}
\end{equation}
The model in \eqref{eq:koopman_def_unforced} can be extended to account for a control variable $u$. We can start by defining an augmented feature map $\phi_t\coloneq(\psi(x_t), u_t)\in \cH \oplus \cU$.  
 
For linear operators $A:\cH \to \cH$, $B: \cU \to \cH$, state-of-the-art approaches assume that $\mathcal K$ admits the following control-affine structure \cite{Korda2018,haggerty2023control,caldarelli2025linear,heeg2026limitations}\footnote{We refer to $\cK$ as the Koopman operator. Notice that when $\psi$ is the canonical feature map of an RKHS with kernel $k$, \eqref{eq:koopman_def_unforced} is the adjoint of the standard Koopman operator $\mathcal K_{\mathrm{std}}$, since $(\mathcal K_{\mathrm{std}}f)(x)=\mathbb E[f(x_t^+)\mid x_t=x]$ and $f(x)=\langle f,k_x\rangle_{\mathcal H}$ imply $\mathcal K_{\mathrm{std}}^*k_x=\mathbb E[k_{x_t^+}\mid x_t=x]$.}: 
\begin{align}
    \cK \phi_t &= \mathbb E[\psi(x_t^+)\ |\ x_t, u_t]\nonumber\\
    &=A\psi(x_t)+B u_t.\label{eq:koopman_ctrl_affine}
\end{align}
For an initial lifted state $z_0\coloneqq \psi(x_0)$, define $z_t$ as the conditional expected lifted state. Then, the model in \eqref{eq:koopman_ctrl_affine} defines a linear time invariant (LTI) system in $\cH$, namely,
\begin{equation}
    \hat z_t^+ = Az_t + Bu_t, \quad t \in \mathbb N.
\end{equation}
\subsubsection{Koopman model}
The operator $\cK$ may be unknown, and need to be estimated from data. This can be achieved via EDMD \cite{Williams2015} with control \cite{Proctor2016}. Having collected $n$ tuples of transition samples $\{(x_i,u_i,x_i^+)\}_{i=1}^{n}$, where $x_i^+ \sim P(\cdot\ |\ x_i, u_i) $, the following regularized least-squares problem is solved:
\begin{equation}
    \widehat{\mathcal K} = \argmin_{W\in \HS(\cH \oplus \cU, \cH)} \sum_{i=1}^n\|\psi(x_{i}^+) - W \phi_i\|^2_\cH + \lambda \| W \|^2_\HS,\label{eq:koopman_regr}
\end{equation}
 $\lambda>0$ being a regularization parameter. Problem \eqref{eq:koopman_regr} is strictly convex and coercive and therefore admits a unique closed form solution \cite{Korda2018}.
\subsubsection{Lifting function}
Choosing the lifting map $\psi(x)$ is a crucial design choice when constructing a Koopman model. When dealing with complex, nonlinear system dynamics, one may opt for a blanket approach to lifting the states, such as a neural network or random features. 

In this work, we consider RFFs for efficient lifting \cite{Rahimi2007}. Given a matrix $\omega \in \mathbb R^{d\times m}$ and a bias vector $b \in \mathbb R^m$, RFFs are a higher-dimensional feature map defined as
\begin{equation}
    \psi(x) = \sqrt{\frac{2}{m}} \cos(\omega^{\top}x + b).\label{eq:rffs}
\end{equation}
RFFs can be seen as an approximation of the feature map of a stationary kernel \cite{Rahimi2007,rudi2017generalization}. For instance, for a Gaussian kernel $k_{\textrm{Gauss}}$, it holds that $k_{\textrm{Gauss}}(x,x')= \exp\left({-\frac{{\lVert x- x'\rVert}^2}{2\sigma^2}}\right) \approx \psi(x)^{\top} \psi(x')$, whenever the RFFs parameters are obtained by: sampling the columns of $\omega$ from $p(\omega) \sim \mathcal N \left(0, \frac{1}{\sigma^2}I\right)$; sampling the entries in $b$ uniformly from $[0, 2\pi]$.
When using RFFs, we have $\cH= \mathbb R^m$, $m$ being the number of chosen features. Moreover, an RFF can be formulated as a single-layer neural network: it consists of the weighted sum of inputs $x$ plus a bias, to which an activation function ($\cos$) is applied. RFF models can be linked to the  \emph{neural tangent kernel}\cite{jacot2018neural,lee2019wide}.

\section{Methods}
\label{sec:methods}

Our approach consists of the combination of Koopman modeling and symmetry priors, embedded in an actor-critic RL algorithm. We utilize the equivariant Koopman model prediction, learned online concurrently with the RL, as privileged critic input, and we constrain the actor and critic to be $\mathbb G$-equivariant and $\mathbb G$-invariant, respectively.

For the privileged observation we introduce a novel means of distilling the information. The use of RFFs as a lifting function for our Koopman model is a pragmatic choice: it needs to be computed only once, while an autoencoder must continually update the encoder and decoder in addition to the Koopman model throughout RL training. Additionally, we show that RFFs and an Extended Dynamic Mode Decomposition (EDMD) with control Koopman learning strategy can be made $\mathbb G$-equivariant to incorporate symmetry priors.

\subsection{Equivariant Koopman Prediction}

For a Koopman prediction $\hat z_t^+=\cK \phi(x_t, u_t)=A\psi(x_t)+Bu_t$ to be equivariant, $\psi$ and $\cK$ must be equivariant functions with respect to their inputs. Since we consider a controlled system, we use EDMD \cite{Williams2015} with control inputs \cite{Proctor2016} to approximate the Koopman model. 
We choose to employ an equivariant RFF lifting function, which can be obtained using the standard strategy of group averaging \eqref{eq:rffs} with \eqref{eq:group_avg}, for a representation $\rho_{\cH}$ on the lifted space:
\begin{equation}
    \widehat \psi_{\mathrm{eq}}(x)=\frac{1}{|\mathbb G|}\sum_{g \in \mathbb G} \rho_{\cH}(g) \psi(\rho_{\mathcal X}(g)^{-1}x).
    \label{eq:rff_group_avg}
\end{equation}
However, this approach requires $\psi(x)$ to be evaluated $|\mathbb G|$ times per input. 
Our approach prioritizes training efficiency, and for this reason we choose a lifting function which is equivariant by construction. Rather than using \eqref{eq:rff_group_avg}, we initialize the RFF function in such a way that it is equivariant a priori. This is done by designing the lifted space to contain $\frac{m}{|\mathbb G|}$ copies of the regular representation, so that each $\rho_{\cH}(g)$ is a permutation matrix. Then, $\omega$ is sampled from an equivariant basis such that $\omega^{\top} \rho_{\cX}(g) = \rho_{\cH}(g) \omega^{\top}$. Each of the $m/{|\mathbb G|}$ regular fields is assigned a single bias $\tilde b_j \sim \cU[0,2\pi]$ which is shared by all the group elements, so that the bias vector is composed as $b= \tilde b \otimes \boldsymbol{1}_{|\mathbb G|}$. Thus $\rho_{\cH}(g) b = b$ and $b$ is group invariant \cite{Cesa2022}. Since the permutation matrices commute with the element-wise cosine operation, we can show that
\begin{equation}
    \begin{aligned}
        \psi_{\textrm{eq}}(\rho_{\cX}(g) x)&=\sqrt{\frac{2}{m}} \cos \left(\rho_{\cH}(g)(\omega^{\top}x+b)\right) \\
        &=\rho_{\cH}(g) \psi_{\textrm{eq}}(x).
    \end{aligned}
\end{equation}
By applying this strategy, $\psi_{\textrm{eq}}(x)$ only needs to be evaluated once for each input.

To impose equivariance, we employ \eqref{eq:group_avg} to compute an equivariant Koopman model, namely,
\begin{equation}
    \widehat{\mathcal K}_{\mathrm{eq}}=\frac{1}{|\mathbb G|}\sum_{g \in \mathbb G} \rho_{\cH}(g)\, \widehat \cK\, \textrm{diag}\left( \rho_{\cH}(g), \rho_{\cU}(g)\right)^{-1},
    \label{eq:k_group_avg}
\end{equation}
where $\cH$ and $\cU$ are the lifted state and action spaces. This operation projects the unconstrained Koopman operator solution onto the equivariant subspace. The resultant Koopman approximation acts on the augmented feature map to produce an equivariant prediction of the lifted state: $\widehat{\mathcal K}_{\mathrm{eq}}\phi(x_t, u_t)=\hat z_t^+$.

\subsection{Online Koopman Approximation}
During RL training, as the agent learns, the landscape of visited states changes. Therefore it is necessary to update the Koopman approximation online to reflect this evolution. Before training, we initialize the model from a set of rollouts collected with the initial policy. During training, we incorporate the non-terminal transitions collected at each iteration, which are already generated for the policy update, so the Koopman model requires no separate data collection or storage. 

Our implementation uses single-step Koopman predictions. 
At each RL training iteration, the current on-policy batch of $n_{nt} \le n_b$ transitions is used to construct lifted data matrices
\begin{equation}
\begin{aligned}
    \Phi_{X,i} &:= \begin{bmatrix}
        \psi(x_{1,i}) & \psi(x_{2,i}) & \dots & \psi(x_{n_{nt},i}) \\
        u_{1,i} & u_{2,i} & \dots & u_{n_{nt},i}
    \end{bmatrix} \in \mathbb R^{(m+p)\times n_{nt}}, \\
    \Psi_{Y,i} &:= \begin{bmatrix}
        \psi(x^+_{1,i}) & \psi(x^+_{2,i}) & \dots & \psi(x^+_{n_{nt},i})
    \end{bmatrix} \in \mathbb R^{m\times n_{nt}}.
\end{aligned}
\end{equation}
Then we perform incremental updates of the Gram matrices with 
\begin{equation}
    \begin{aligned}
        G_X&\gets G_X+\Phi_{X,i} \Phi_{X,i}^{\top}, \\ G_{XY}&\gets G_{XY}+\Psi_{Y,i} \Phi_{X,i}^{\top},
    \end{aligned}
    \label{eq:gram_update}
\end{equation} 
similarly to \cite{Giannakis2023}. These matrices are then used to calculate $\widehat{\mathcal K}$. Specifically, at each training iteration, we compute the regularized least squares solution,
\begin{equation}
    \widehat{\mathcal K} = G_{XY}(G_X + \lambda I)^{-1}, \qquad
    \lambda = \mu\, \lambda_{\max}(G_X),
\end{equation}
where $\lambda_{\max}(G_X)$ is the maximum eigenvalue of $G_X$. Since $G_X$ grows with each new set of transitions that are used to update it, $\mu > 0$, a scaling parameter, is used to ensure that the regularization $\lambda$ remains at a constant strength with respect to $G_X$. Subsequently, \eqref{eq:k_group_avg} is used to calculate the $\mathbb G$-equivariant data-driven Koopman approximation $\widehat{\mathcal K}_{\mathrm{eq}}$, where due to the robot's sagittal symmetry we consider $\mathbb G = \mathbb C_2 := \{e,g_s\}$. We note that this post-hoc group averaging strategy is computationally cheaper than performing EDMD over the equivariant subspace directly. For dense matrices $\rho_{\cH}, \rho_{\cU}$, it avoids the additional $\mathcal O(|\mathbb G| (m+p)^3)$ complexity of group averaging the kernel Gram matrix $G_X$. 

\begin{algorithm}[H]
\caption{RL with Equivariant Koopman Predictions}
\label{alg:equiv_koopman_rl}
\begin{algorithmic}[1]
\State Initialize policy $\pi_\theta$, critic $V_\xi$, rollout storage $\mathcal{D}$
\State Sample equivariant frequencies $\omega$ and invariant phases $b$ to define RFF lifting function $\psi_{\mathrm{eq}}(x)$
\State Collect initial rollouts; initialize $G_X, G_{XY}$ and $\widehat{\mathcal K}_{\mathrm{eq}}$
\For{each learning iteration}
    \For{each environment step}
        \State Sample $u \sim \pi_\theta(\cdot \mid x)$
        \State Predict $\hat z^+ \gets \widehat{\mathcal K}_{\mathrm{eq}}\,\phi\big(x, \mu_\theta(x)\big)$
        \State Step the environment; store $(x, u, r, x^+, \hat z^+)$ in $\mathcal D$
    \EndFor
    \State Compute advantages with GAE using $V_\xi(x, \hat z^+)$
    \State Update actor $\pi_\theta$ and critic $V_\xi(x, \hat z^+)$ with PPO on minibatches from $\mathcal D$
    \State Form input $\Phi_X \gets [\psi_{\mathrm{eq}}(x)^{\top}, u^{\top}]^{\top}$ and target $\Psi_Y \gets \psi_{\mathrm{eq}}(x^+)$ from $\mathcal{D}$
    \State Update Gram matrices and $\lambda$: $G_X \gets G_X + \Phi_X \Phi_X^{\top}$, $G_{XY} \gets G_{XY} + \Psi_Y \Phi_X^{\top}$, $\lambda \gets \mu \lambda_{\max}(G_X)$
    \State Solve EDMD with control: $\widehat{\mathcal K} \gets G_{XY}(G_X + \lambda I)^{-1}$
    \State Compute equivariant Koopman operator via group average: $\widehat{\mathcal K}_{\mathrm{eq}}\gets \frac{1}{|\mathbb G|}\sum_{g \in \mathbb G} \rho_{\cH}(g) \widehat \cK \textrm{diag}\left( \rho_{\cH}(g), \rho_{\cU}(g)\right)^{-1}$
    \State Clear $\mathcal D$
\EndFor
\end{algorithmic}
\end{algorithm}

\subsection{Symmetric PPO with Latent State Privileged Observations}

In order to produce an equivariant policy, we require the actor network $\pi_{\theta}$ to be $\mathbb G$-equivariant and the critic network $V_{\xi}$ to be $\mathbb G$-invariant, such that 
\begin{equation}
        \pi_{\theta}(\rho_{\mathcal X}(g) x) = \rho_{\mathcal U}(g) \pi_{\theta}(x), \quad
        V_{\xi}(\rho_{\mathcal X}(g) x) = V_{\xi}(x).
\end{equation}
Using this symmetric actor-critic architecture, we then provide a single equivariant Koopman state prediction as a privileged critic observation such that $V_{\xi}(x, \hat z^+)$. The prediction $\hat z^+$ is computed using the mean action sampled from the policy: $\hat z^+=\widehat \cK_{\textrm{eq}} \phi(x, \mu_{\theta}(x))$.
In summary, the proposed approach incorporates symmetry constraints within the actor, critic, and privileged Koopman prediction observation. We emphasize that this strategy can be employed for any actor-critic algorithm. The details of our approach are shown in \Cref{alg:equiv_koopman_rl}.

\section{Koopman Sample Complexity Analysis}\label{sec:theory}

In this section, we study whether, and by how much, imposing equivariance on the Koopman operator can reduce the number $n$ of transition samples $\{(x_i,u_i,x_i^+)\}_{i=1}^{n}$ required to achieve a given prediction error, and how this sample complexity depends on the chosen feature space, the underlying dynamics, and the group action defining equivariance.

For this analysis, we assume that the Koopman operator $\mathcal K\in\mathrm{HS}(\mathcal H\oplus\mathcal U,\mathcal H)$ admits the control-affine structure in \eqref{eq:koopman_ctrl_affine}, with $\mathcal U=\mathbb R^p$ and controls restricted to a
bounded $\mathbb G$-invariant subset of $\mathcal U$,
and that we observe $n$ i.i.d.\ transitions with $(x_i,u_i)\sim\nu$.
Such samples may be obtained when independent resets of the system are available.
Extending the analysis to trajectory data would require additional mixing or ergodicity assumptions \cite{kachaiev2026learning} and concentration bounds for dependent samples, typically involving a reduced effective sample size. We leave this dependence aspect for future work and focus here on the effect of equivariance on finite-sample estimation.
We assume that the controlled dynamics respect the morphological symmetry,
\(
P(\rho_{\mathcal X}(g)A\mid \rho_{\mathcal X}(g)x,\rho_{\mathcal U}(g)u)=P(A\mid x,u),
\)
so that the Koopman operator is equivariant.
We further assume that $\mathbb G$ is compact, with normalized Haar measure $dg$, $\rho_{\mathcal U}$ is norm-preserving, and the kernel
$k(x,x'):=\langle\psi(x),\psi(x')\rangle_{\mathcal H}$
is $\mathbb G$-shift-invariant and satisfies
$\sup_{x\in\mathcal X}k(x,x)<\infty$.
Under these assumptions, we denote by $\widehat{\mathcal K}_{\mathrm c}$ the solution of the regularized least-squares problem in \eqref{eq:koopman_regr} restricted to $\mathbb G$-equivariant Hilbert--Schmidt operators, as characterized in \Cref{lem:eq-ridge-orbit-average}.
This estimator generally differs from the post-hoc estimate in \eqref{eq:k_group_avg}; the two coincide when the empirical input covariance is $\mathbb G$-invariant.
Finally, to capture the statistical effect of equivariance, we introduce an \emph{equivariant capacity}. Define $\rho_{\mathcal H}$\footnote{The analysis allows $\mathcal H$ to be finite- or infinite-dimensional, with complexity controlled through $\mathcal N_{\mathrm{eq}}(\eta)$ rather than $\dim(\mathcal H)$. This provides a natural basis for future work on how the finite-dimensional RFF Koopman estimator approximates its full-RKHS counterpart. Such a result should follow by combining the present analysis with standard random-feature approximation results \cite{rudi2017generalization}.} by
$\psi(\rho_{\mathcal X}(g)x)=\rho_{\mathcal H}(g)\psi(x)$, set
$g\!\cdot\!\phi_t=(\rho_{\mathcal H}(g)\psi(x_t),\rho_{\mathcal U}(g)u_t)$, and define the orbit-averaged covariance
\(
\Sigma:=
\mathbb E\!\int_{\mathbb G}
(g\!\cdot\!\phi_t)\otimes(g\!\cdot\!\phi_t)\,dg.
\)
Write \(\eta:=\lambda/n\) and \(\Sigma_\eta:=\Sigma+\eta I\).
The equivariant capacity is
\[
\begin{aligned}
\mathcal{N}_{\mathrm{eq}}(\eta)
:=\;&\mathbb E\!\int_{\mathbb G}
\big\langle \psi(x_t^+),
\psi(\rho_{\mathcal X}(g)x_t^+)\big\rangle_{\mathcal H} \\
&\times
\big\langle
\Sigma_\eta^{-1/2}\phi_t,\,
\Sigma_\eta^{-1/2}(g\!\cdot\!\phi_t)
\big\rangle_{\mathcal H\oplus\mathcal U}
\,dg.
\end{aligned}
\]
We assume $\mathcal N_{\mathrm{eq}}(\eta)\le Q\eta^{-\alpha}$ for
$0<\eta\le1$, with $Q>0$ and $\alpha\in(0,1]$. This quantity measures the effective complexity of the learning problem after imposing equivariance. The following result makes its role in finite-sample estimation precise.

\begin{theorem}[Finite-sample equivariant controlled Koopman bound]\label{th}
Under the assumptions above, fix \(\delta\in(0,1)\). For sufficiently large
\(n\), choosing
\(
\lambda \asymp
n\left(
Q\,\frac{\log(4n/\delta)}{n}
\right)^{\frac{1}{1+\alpha}}
\)\footnote{We write $a\asymp b$ if $cb\le a\le Cb$, and $a\lesssim b$ if $a\le Cb$, for positive constants $c,C$ independent of $n$, $\delta$, and $Q$.}
gives, with probability at least \(1-\delta\),
\[
\left(
\mathbb E_{(x_t,u_t)\sim\nu}
\left\|
(\widehat{\mathcal K}_{\mathrm c}-\mathcal K)\phi_t
\right\|_{\mathcal H}^{2}
\right)^{1/2}
\lesssim
\left(
Q\,\frac{\log(4n/\delta)}{n}
\right)^{\frac{1}{2(1+\alpha)}} .
\]
\end{theorem}
\begin{proof}[Proof sketch]
We prove the result through a more general finite-sample analysis of equivariant Hilbert-valued KRR. We formulate equivariance as an orthogonal projection in Hilbert--Schmidt operator space. The main difficulty is that a nontrivial action on the output space generally leads to a non-separable operator-valued kernel, so existing Hilbert-valued KRR results do not apply directly \cite{ciliberto2020general}.
To handle this, we use the equivariant capacity defined above, which captures the joint action on the input and output spaces. The finite-sample bound then follows by combining operator concentration for the empirical covariance with a Hilbert-space Bernstein inequality for the stochastic residual, whose size is controlled by this capacity. The controlled Koopman result then follows as a special case. Full details are given in the Appendix.
\end{proof}
\Cref{th} makes the statistical effect of equivariance explicit through the capacity $\mathcal N_{\mathrm{eq}}(\eta)$. In particular, under $\mathcal N_{\mathrm{eq}}(\eta)\le Q\eta^{-\alpha}$, the constant $Q$ controls the prefactor in the error bound, while $\alpha$ controls its exponent. In the unconstrained case\cite{ciliberto2020general}, the usual finite-sample bound has the same form, but with the standard effective dimension $\mathcal N(\eta):=\operatorname{Tr}\!\left(\Sigma_0(\Sigma_0+\eta I)^{-1}\right)$, where $\Sigma_0:=\mathbb E[\phi_t\otimes\phi_t]$, in place of $\mathcal N_{\mathrm{eq}}(\eta)$. As a consistency check, \Cref{th} recovers the unconstrained case for $\mathbb G=\{e\}$. Indeed, the group average is then the identity, the equivariance constraint is vacuous, and $\mathcal N_{\mathrm{eq}}(\eta)=\mathbb E[\|\psi(x_t^+)\|_{\mathcal H}^2\|(\Sigma_0+\eta I)^{-1/2}\phi_t\|^2]\le \kappa_\psi^2\mathcal N(\eta)$, where $\kappa_\psi:=\sup_x\|\psi(x)\|_{\mathcal H}$. For a nontrivial symmetry, if the sampling distribution is $\mathbb G$-invariant, $\Sigma=\Sigma_0$ and contractivity of the equivariant projection gives the same upper bound, $\mathcal N_{\mathrm{eq}}(\eta)\le \kappa_\psi^2\mathcal N(\eta)$. Importantly, this upper bound can be strict. Hence, equivariance cannot worsen the capacity term and can improve it through a smaller constant $Q$ or a better exponent $\alpha$. Quantifying this improvement is problem-specific and typically requires spectral and representation-theoretic tools, such as an isotypic decomposition of the RKHS representation. Examples~\ref{ex:ref} and~\ref{ex:sob} illustrate, respectively, a constant-factor improvement and an improved rate exponent.
\begin{example}[Reflection symmetry]\label{ex:ref}
Let \(\mathbb G=\{-1,1\}\) act on the periodic domain \(\mathbb T\) by
\(g\cdot x=\rho_{\mathcal X}(g)x\), with an invariant input distribution and a two-dimensional
output decomposed into odd and even components, with
\(|y_1|,|y_2|\le B\) almost surely. As shown in
Appendix, Example~\ref{ex:app-reflection}, equivariance improves the capacity
bound from \(\mathcal N_{\mathrm{vec}}(\eta)\le
2B^2\mathcal N(\eta)\) to
\(\mathcal N_{\mathrm{eq}}(\eta)\le B^2\mathcal N(\eta)\).
These capacity bounds differ by a factor two in their
prefactor $Q$, while the exponent $\alpha$ is unchanged.
By \Cref{th}, this corresponds, up to logarithmic factors,
to achieving the same prediction-error guarantee with
half as many samples.
\end{example}
\begin{example}[Invariant Sobolev symmetry]\label{ex:sob}
Let \(M\) be a compact manifold with an invariant Sobolev RKHS of smoothness
\(s>\dim(M)/2\), and let a compact Lie group \(\mathbb G\) act freely, smoothly, and
isometrically on \(M\). Writing
\(d_{\mathrm{quot}}=\dim(M/\mathbb G)=\dim(M)-\dim(\mathbb G)>0\), the capacity exponent is
\(\alpha=d_{\mathrm{quot}}/(2s)\), and the prediction-error bound scales, up to
logarithmic factors, as \(n^{-s/(2s+d_{\mathrm{quot}})}\). Thus,
positive-dimensional symmetries improve the rate exponent by replacing the
ambient dimension with the quotient dimension; see Appendix,
Example~\ref{ex:app-sobolev}.
\end{example}

\section{Experimental Setup}
\label{sec:setup}
\begin{table*}
\centering
\caption{Summary of experimental setup.}
\label{tab:env_details}
\begin{tabular*}{0.97\linewidth}{l|llllllll}
\toprule
Task & Simulator & \# Iterations & \# Envs & $n_b$ & $x$ vector & $u$ vector & $\sigma$ & $\mu$ \\
\midrule
\emph{stand dance} & Isaac Gym & 30000 & 8192 & 196608 & $[\bar g, \bar f,  v_{xy}^{\text{des}}, \omega_{z}^{\text{des}}, q, \dot q, u_{\text{prev}}, \varphi_{\text{rear}}] \in \mathbb R^{47}$ & $q^{\text{des}} \in \mathbb R^{12}$ & 64 & $10^{-10}$ \\
\emph{walk slope}  & Isaac Gym & 30000 & 8192 & 196608 & $[\bar g, \bar f, v_{xy}^{\text{des}}, \omega_{z}^{\text{des}}, q, \dot q, u_{\text{prev}}, \varphi_{\text{rear}}] \in \mathbb R^{47}$ & $q^{\text{des}} \in \mathbb R^{12}$ & 64 & $10^{-10}$  \\
\emph{push door} & Isaac Gym & 18000 & 8192 & 196608 & $[\bar g, \bar f, q, u_{\text{prev}}, \varphi, -\varphi, x_B, x_{\text{door}}, n_{\text{door}}, v_{\text{LR}}] \in \mathbb R^{43}$ & $q^{\text{des}} \in \mathbb R^{12}$ & 64 & $10^{-10}$  \\
\emph{motor failure} & Isaac Lab & 18000 & 16384 & 393216 & $[v_B, \omega_B, \bar g, v_{xy}^{\text{des}}, \omega_{z}^{\text{des}}, q, \dot q, u_{\text{prev}}, \varphi] \in \mathbb R^{60}$ & $q^{\text{des}} \in \mathbb R^{12}$ & 32 & $10^{-8}$  \\
\bottomrule
\end{tabular*}
\end{table*}

The performance of our method is validated for two different quadruped robots across multiple tasks. In simulation, we test 3 tasks from \cite{Li2024b} which require standing up and walking on hind legs: \emph{stand dance}, \emph{walk slope}, and \emph{push door}, on the Xiaomi CyberDog 2 robot. On the Unitree Go2 platform, we test a \emph{motor failure} task for which the robot must walk over rough terrain with one or more legs disabled. For RL training, we use the widely-adopted RSL-RL \cite{schwarke2025rslrl} PPO implementation with the Isaac Lab simulator and its precursor, Isaac Gym. Isaac Gym training is done on a Nvidia A100 GPU, while Isaac Lab training uses a Nvidia L40S GPU. For equivariant approaches, the lifted space contains $m/|\mathbb G|$ copies of the regular representation of the symmetry group we consider, $\mathbb C_2$. We set $m = 3n_x$ for all RFF-based methods. For eRFF and eRFFKooP, $m$ must be a multiple of $|\mathbb G|=2$, so we use $m/|\mathbb G|=\textrm{round}(3 n_x/2)$. The RFF sampling bandwidth $\sigma$ and EDMD ridge scaling parameter $\mu$ values are tuned based on offline transitions. Individual task settings are reported in \Cref{tab:env_details}. The initialization of $\widehat \cK$ is performed with a buffer with 100000 transitions.

To implement our approach we make use of these open source libraries: \texttt{DynamicsHarmonicsAnalysis}~\cite{Apraez2024} and \texttt{MorphoSymm}~\cite{Ordonez2025} for symmetry priors and \texttt{ESCNN}~\cite{Cesa2022} for equivariant networks and lifting function. We perform an ablation study of the use of the lifted state and the Koopman prediction, as well as comparing it to a similar approach which employs a Koopman autoencoder \cite{Delia2026}.

Table \ref{tab:env_details} contains a summary of the considered tasks. Depending on the task, the state $x$ vector variables include the projected gravity $\bar g$, the projected forward vector $\bar f$, the desired linear and angular base velocities $v_{xy}^{\text{des}}, \omega_z^{\text{des}}$, the joint positions and velocities $q, \dot q$, the previous action $u_{\text{prev}}$, and the phase clock data for rear $\varphi_{\text{rear}}$ or all legs $\varphi$. The \emph{push door} task uniquely requires the base position $x_B$, door lower corner position $x_{\text{door}}$ and normal vector $n_{\text{door}}$, and the indicator for whether the task is mirrored $v_{\text{LR}}$. All of these tasks employ a multi-step observation $o_t=[x_{t-j}, \dots, x_t ]$ where $j$ is the number of states contained in the observation. Further details on the CyberDog 2 tasks can be found in \cite{Li2024b}, details on motor failure task in \cite{Turrisi2026}.

We also deploy the motor failure task on the real Go2 robot. For the real world, we communicate the velocity tracking commands via game controller joysticks, and our policy runs at 50 Hz. In these tests the robot is commanded to traverse rough terrain and navigate steps while one leg is disabled.

\section{Results}
\label{sec:results}
We test on 4 different tasks, one of which we also deploy in the real world on the Go2 robot. To evaluate the various facets of the approach we consider several metrics. For overall performance we compare the total episodic return during training and the stability and controllability of the learned Koopman model, while we quantify symmetric behavior via the success rate (SR) and symmetry index (SI) of the policy at inference time when initialized at both in- and out-of-distribution states. We ablate the components of our approach using these metrics for an understanding of how each component affects performance. \Cref{tab:ablation_names} summarizes the methods we examine for ablation.

\begin{table}
\centering
\caption{Summary of ablated methods and their use of equivariance constraints and current or predicted Koopman lifted state as critic input.}
\label{tab:ablation_names}
\begin{tabular}{l|l|l|l}
\toprule
Method & Equiv $\pi_{\theta}$, Inv $V_{\xi}$ & $\phi(x)$ & $\widehat{\mathcal K}_{\mathrm{eq}} \phi(x) $\\
\midrule
\textit{PPO} & & & \\
\hline
\textit{PPOeqic} \cite{Su2024} & \checkmark & & \\
\hline
\textit{SKooP} \cite{Delia2026} & \checkmark & & \checkmark \\
\hline
\textit{RFF} & & \checkmark & \\
\hline
\textit{RFFKooP} & & & \checkmark \\
\hline
\textit{eRFF} & \checkmark & \checkmark & \\
\hline
\textit{eRFFKooP} (Ours) & \checkmark & & \checkmark \\

\bottomrule
\end{tabular}
\end{table}

\subsection{Simulation}
\label{sec:simulation}

\begin{figure*}
    \centering
    \includegraphics[width=\linewidth]{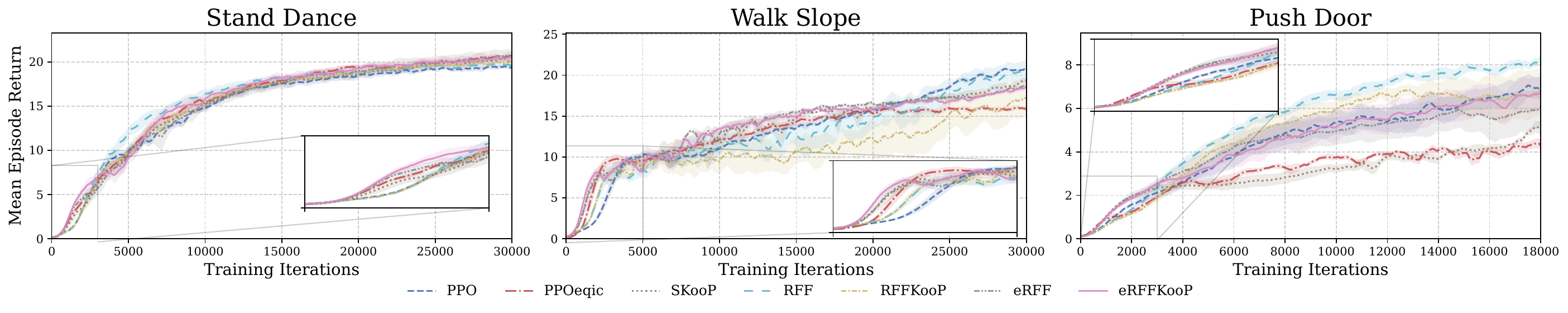}
    \caption{Ablation of training reward for \emph{stand dance}, \emph{walk slope}, and \emph{push door} tasks, each averaged over 5 seeds per ablation.}
    \label{fig:reward_curves}
\end{figure*}

\begin{figure}
    \centering
    \includegraphics[width=\linewidth]{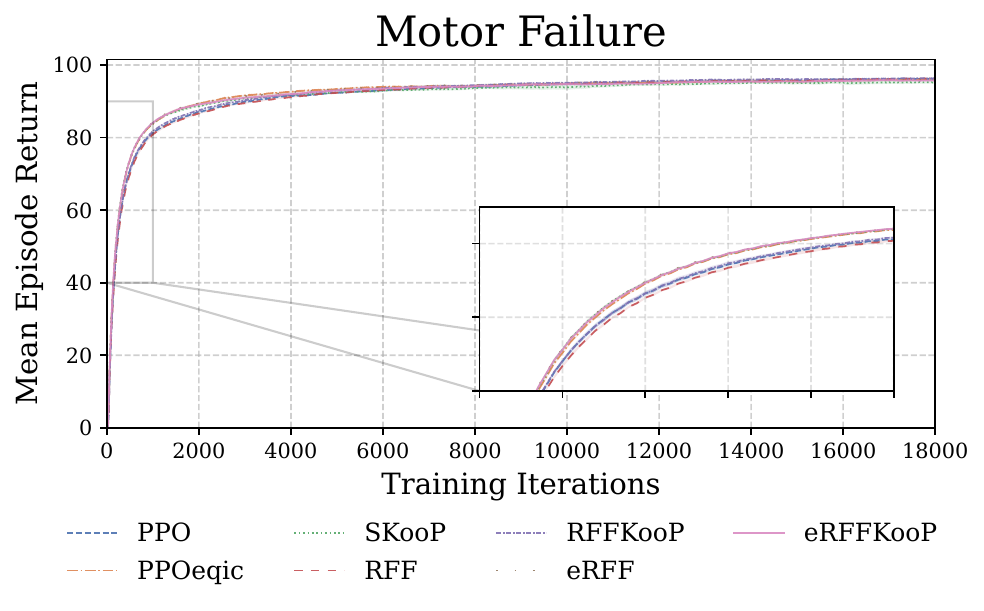}
    \caption{Ablation of training reward on \emph{motor failure} task, averaged over 5 seeds per ablation.}
    \label{fig:fault_loco_reward_curves}
\end{figure}

\begin{table*}
\centering
\caption{Quantitative analysis of policy equivariance for \emph{push door} task, 5 seeds per method.}
\label{tab:si_analysis}
\begin{tabular}{l|llllll}
\toprule
Method & Right SR $\uparrow$ & Left SR $\uparrow$ & SI $\downarrow$ & OOD Right SR $\uparrow$ & OOD Left SR $\uparrow$ & OOD SI $\downarrow$ \\
\toprule
PPO & 87.86 $\pm$ 2.81 & 0.04 $\pm$ 0.04 & 199.81 $\pm$ 0.20 & 54.61 $\pm$ 7.94 & 0.03 $\pm$ 0.04 & 199.78 $\pm$ 0.21 \\
PPOeqic & 42.07 $\pm$ 19.33 & 42.42 $\pm$ 19.12 & 1.52 $\pm$ 1.49 & 26.82 $\pm$ 7.73 & 27.21 $\pm$ 7.59 & 3.46 $\pm$ 1.49 \\
SKooP & 66.47 $\pm$ 6.37 & 65.48 $\pm$ 6.46 & 2.88 $\pm$ 2.17 & 43.35 $\pm$ 3.48 & 42.26 $\pm$ 4.24 & 4.21 $\pm$ 2.32 \\
\midrule
RFF & 86.66 $\pm$ 1.47 & 0.03 $\pm$ 0.02 & 199.85 $\pm$ 0.10 & 49.37 $\pm$ 5.92 & 0.03 $\pm$ 0.02 & 199.74 $\pm$ 0.19 \\
RFFKooP & 84.34 $\pm$ 4.96 & 0.02 $\pm$ 0.01 & 199.91 $\pm$ 0.07 & 45.59 $\pm$ 4.82 & 0.02 $\pm$ 0.01 & 199.84 $\pm$ 0.14 \\
eRFF & 83.38 $\pm$ 2.53 & 83.23 $\pm$ 1.88 & 1.22 $\pm$ 0.36 & 50.83 $\pm$ 4.67 & 49.59 $\pm$ 4.44 & 3.93 $\pm$ 2.05 \\
\toprule
\textbf{eRFFKooP} (Ours) & 85.97 $\pm$ 2.44 & 84.04 $\pm$ 2.82 & 2.33 $\pm$ 1.27 & 47.57 $\pm$ 3.62 & 45.62 $\pm$ 4.44 & 4.36 $\pm$ 2.51 \\
\bottomrule
\end{tabular}
\end{table*}

\subsubsection{Training curves}

This analysis begins with an examination of the training reward curves. For the three bipedal CyberDog 2 tasks displayed in \Cref{fig:reward_curves}, eRFFKooP exhibits initial reward convergence rates steeper than those of SKooP and PPOeqic. This suggests that the use of equivariance within the PPO framework (PPOeqic) is supplemented by use of equivariant Koopman predictions. The RFF and RFFKooP ablations show that the use of a non-equivariant Koopman state as a privileged critic observation also modestly improves the initial policy convergence rate compared to vanilla PPO for the \emph{stand dance} and \emph{walk slope} tasks. Similarly to what was observed in \cite{Delia2026}, the non-equivariant ablations of \emph{push door} converge to high rewards yet have high failure rates on the mirrored task, which is discussed in \Cref{sec:si}. For the motor failure task, the reward convergence behavior between ablations is less pronounced, but follows the same pattern: equivariant approaches converge in fewer iterations to slightly better rewards. The subtlety of the differences for this task is explained by the fact that it is more stable; locomotion with 3-4 contact points is easier to balance than 2 contact points, and in this case the baselines already nearly solve the task. While eRFFKooP was designed to be a comparable approach to the state-of-the-art algorithm SKooP, the converged rewards indicate that the information provided by the equivariant RFF may be sufficient to drive policy improvements. We observe that adding a prediction, as both SKooP and eRFFKooP do, nonetheless provides faster initial reward convergence when the critic is still poor. This is crucial in case the RL algorithms need to be trained with limited computational resources, i.e., a limited number of iterations is allowed, and the efficiency will be further analyzed in \Cref{sec:eff}.

\subsubsection{Training efficiency}
\label{sec:eff}

\begin{table*}
\centering
\caption{Iterations ($\times 10^3$) until the 100-iteration rolling mean of the training return first reaches the return thresholds, and final return (mean over the last 10 iterations, at 30k iterations for \emph{stand dance} and \emph{walk slope} and 18k for \emph{push door}), for CyberDog 2 tasks. Mean $\pm$ standard error over 5 seeds per method.}
\label{tab:iters_to_threshold}
\begin{tabular}{l|lllll}
\toprule
\emph{stand dance} & Iterations to $5$ $\downarrow$ & Iterations to $10$ $\downarrow$ & Iterations to $15$ $\downarrow$ & Iterations to $17.5$ $\downarrow$ & Final Return $\uparrow$\\
\midrule
PPOeqic \cite{Su2024} & 2.25 $\pm$ 0.12 & \textbf{4.98} $\pm$ 0.18 & 8.69 $\pm$ 0.49 & 13.41 $\pm$ 0.69 & 20.49 $\pm$ 0.46 \\
SKooP \cite{Delia2026} & 2.65 $\pm$ 0.31 & 5.00 $\pm$ 0.40 & 9.32 $\pm$ 0.57 & 13.13 $\pm$ 0.58 & 19.30 $\pm$ 1.08 \\
\textbf{eRFFKooP} (Ours) & \textbf{1.97} $\pm$ 0.22 & 5.15 $\pm$ 0.51 & \textbf{8.43} $\pm$ 0.74 & \textbf{12.42} $\pm$ 1.35 & 20.45 $\pm$ 0.20 \\
\toprule
\emph{walk slope} & Iterations to $5$ $\downarrow$ & Iterations to $10$ $\downarrow$ & Iterations to $12.5$ $\downarrow$ & Iterations to $15$ $\downarrow$ & Final Return $\uparrow$\\
\midrule
PPOeqic & 1.72 $\pm$ 0.11 & 3.80 $\pm$ 0.80 & 10.42 $\pm$ 0.61 & 15.54 $\pm$ 0.95 & 16.22 $\pm$ 0.38 \\
SKooP & 1.52 $\pm$ 0.21 & \textbf{3.22} $\pm$ 0.75 & 7.33 $\pm$ 0.94 & 12.45 $\pm$ 1.26 & 19.62 $\pm$ 0.50 \\
\textbf{eRFFKooP} & \textbf{1.26} $\pm$ 0.09 & 3.41 $\pm$ 0.62 & \textbf{6.96} $\pm$ 0.56 & \textbf{11.62} $\pm$ 0.69 & 18.20 $\pm$ 0.21 \\
\toprule
\emph{push door} & Iterations to $1$ $\downarrow$ & Iterations to $2$ $\downarrow$ & Iterations to $3$ $\downarrow$ & Iterations to $4$ $\downarrow$ & Final Return $\uparrow$\\
\midrule
PPOeqic & 1.35 $\pm$ 0.27 & 3.00 $\pm$ 0.16 & 5.15 $\pm$ 0.44 & 9.93 $\pm$ 0.35 & 4.44 $\pm$ 0.40 \\
SKooP & \textbf{1.03} $\pm$ 0.02 & \textbf{2.15} $\pm$ 0.24 & 7.82 $\pm$ 1.00 & 11.82 $\pm$ 1.02 & 5.13 $\pm$ 0.21 \\
\textbf{eRFFKooP} & \textbf{1.03} $\pm$ 0.03 & 2.29 $\pm$ 0.22 & \textbf{4.50} $\pm$ 0.86 & \textbf{6.43} $\pm$ 0.85 & 6.89 $\pm$ 0.88 \\

\bottomrule
\end{tabular}
\end{table*}

We analyze the number of iterations to reach threshold returns and the training time, per ablation method, for policies each trained on a dedicated A100 GPU. We perform an analysis on the CyberDog 2 tasks, with results shown in \Cref{tab:iters_to_threshold}. The table shows that for the majority of the reward thresholds considered, eRFFKooP reaches them before PPOeqic and SKooP. In terms of reward convergence, SKooP is competitive with eRFFKooP, indicating the benefit of equivariance and Koopman critic predictions. However, SKooP takes by far the longest, and its long training time outweighs the advantage of reducing the iterations to converge. For \emph{stand dance}, PPOeqic is $\sim$3.5 h ($\sim$18.2\%) faster and \textbf{eRFFKooP is $\sim$2 h ($\sim$10.7\%) faster}. Furthermore, eRFFKooP converges to a reward comparable with that of SKooP, with less variance. 
Overall, as shown in \Cref{fig:reward_curves,fig:fault_loco_reward_curves}, eRFFKooP can achieve comparable gains in policy quality compared to SKooP, while saving a substantial amount of training time.

\subsubsection{Symmetric behavior}
\label{sec:si}
In addition to the mean return curve during training, we also examine the performance of the trained equivariant policies at inference time. We focus on the \emph{push door} task, which has a clear definition of success rate (SR): opening the door  $\geq 60^{\circ}$ and traversing it. We evaluate this metric for 10000 environments for each of the 5 seeds per ablation method, reporting the overall mean and standard deviation. We also evaluate SR for out-of-distribution (OOD) initial states, where the base orientation is randomized $\pm 15^{\circ}$ around each axis. For standard and OOD scenarios, we compute the symmetry index (SI) between the original and mirrored task as $\text{SI} := \frac{2|\textrm{SR}-\textrm{SR}_{\textrm{mirror}}|}{\textrm{SR}+\textrm{SR}_{\textrm{mirror}}} \times 100\%$.

Findings, displayed in \Cref{tab:si_analysis}, show that eRFFKooP performs comparably to standard PPO for the trained task. Both eRFF and eRFFKooP outperform the existing equivariant policy methods, PPOeqic and SKooP, by several percentage points in terms of trained and mirrored task SR, while maintaining a comparable SI. Compared to the same approach without symmetry constraints, RFFKooP, our method achieves a similar SR for the trained task and maintains it for the mirrored task, whereas RFFKooP has a SR of almost 0 when the task is mirrored. This result showcases the beneficial effect of adding symmetry constraints. 

\begin{figure}
    \centering
    \includegraphics[width=\linewidth]{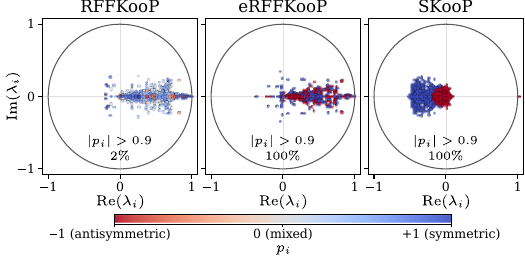}
    \caption{Eigenvalue landscape of $A$ for RFFKooP, eRFFKooP and SKooP on \emph{push door} (all 5 seeds per method), colored by parity $p_i \in [-1, 1]$ of the eigenfunction $\xi_i$ under the reflection $\rho_{\cX}(g_s)$ \eqref{eq:parity}: $p_i = +1$ symmetric, $p_i = -1$ antisymmetric, near 0 mixed. Pure parity is the percentage of eigenvalues with $|p_i| > 0.9$.}
    \label{fig:eigvals}
\end{figure}

\subsubsection{Sim-to-sim transfer}

\begin{figure}
    \centering
    \includegraphics[width=\linewidth]{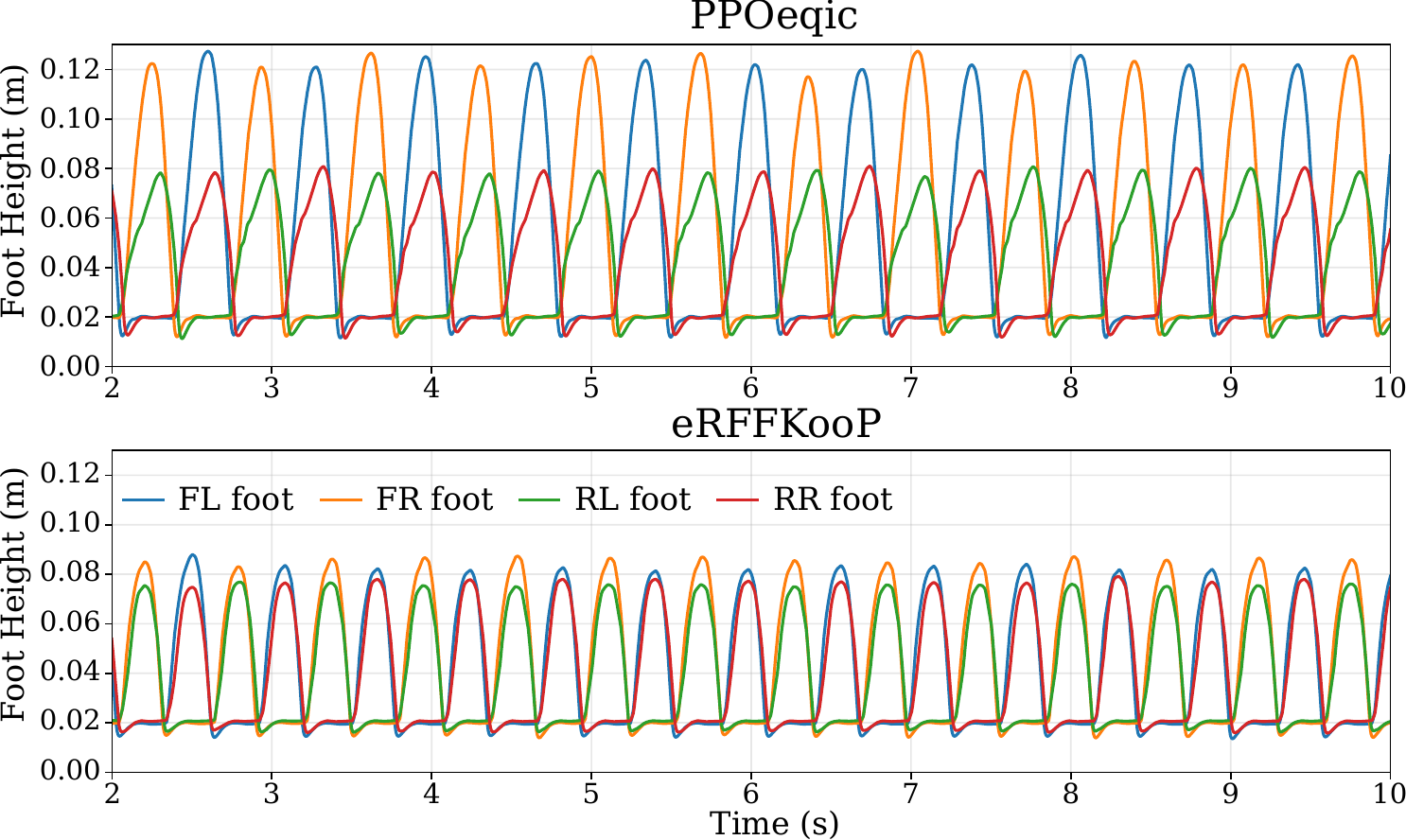}
    \caption{Comparison of sample steady-state learned gait between PPOeqic and eRFFKooP.}
    \label{fig:mujoco_gait}
\end{figure}

We also compare the robustness of the trained policies by testing them in MuJoCo. \Cref{fig:mujoco_gait} shows learned foot height trajectories for the motor failure task for one policy per method, when none of the legs are disabled and on flat terrain. This visual shows that PPOeqic may learn more extreme locomotion, lifting its front feet very high during each swing phase. This behavior may be helpful for traversing steps, but is less efficient.

\subsubsection{Koopman spectral analysis}

One of our central claims is eRFFKooP's interpretability, and we validate this via analysis of the learned Koopman models. We collect $N=20000$ states per seed via inference rollouts. \Cref{fig:eigvals} shows that RFFKooP, eRFFKooP, and SKooP each have distinct spectral properties. We consider both the eigenvalues $\lambda_i$ and the parity of their corresponding eigenfunctions $\xi_i = w_i^H\psi$, where $w_i$ is the $i$th left eigenvector of $A$, using
\begin{equation}
\begin{aligned}
    p_i &= \frac{\operatorname{Re}\sum_{n=1}^{N} \overline{\tilde\xi_i(x_n)}\;\tilde\xi_i\big(\rho_{\mathcal X}(g_s)\,x_n\big)}{\sum_{n=1}^{N} \big|\tilde\xi_i(x_n)\big|^2}, \\
    \tilde\xi_i(x) &= \xi_i(x) - \frac{1}{N}\sum_{n=1}^{N}\xi_i(x_n),
\end{aligned}
\label{eq:parity}
\end{equation}
where $\overline{(\cdot)}$ denotes a complex conjugate.
The plot confirms that the architectural equivariance constraint ensures that all of the modes are either symmetric or antisymmetric, for both our method and SKooP, the autoencoder method. For RFFKooP, instead, only $\sim$2\% of the learned eigenvalues achieve parity. \Cref{fig:eigvals} also shows a marked difference in the distribution of eigenvalues between eRFFKooP and SKooP: SKooP seeds learn a single eigenvalue $\lambda_1 \approx 1$, while the rest of the eigenvalues are close to 0, indicating a single non-decaying property of the system and otherwise rapidly-decaying dynamics. On the other hand, eRFFKooP learns a more balanced distribution with $|\lambda_i|$ ranging from 0 to 1. Also, SKooP's symmetric and antisymmetric modes form separate clusters (mean $\textrm{Re}(\lambda_i)$ = $-$0.31 and $-$0.04), while eRFFKooP's overlap (mean $\textrm{Re}(\lambda_i)$ = $+$0.40 and $+$0.38). 26.4\% of eRFFKooP's modes have time constant $\tau > 0.04$ s, or 2 control timesteps ($|\lambda_i| > 0.61$), compared to 0.8\% for SKooP. This means that most of SKooP's modes start to decay within 2 timesteps.

\subsection{Real-world deployment}

\begin{table*}
\caption{Real-world deployment of the motor-failure policies on step terrain. One teleoperated run per method; each run is split into a no-failure phase, a rear-left (RL) failure and a rear-right (RR) failure.}
\label{tab:hardware}
\centering
\begin{tabular}{llcccccccc}
\toprule
Condition & Method & Duration [s] & Distance [m] & Speed [m/s] & Power [W] & CoT & Torque RMS [Nm] & Roll RMS [$^\circ$] & Pitch RMS [$^\circ$] \\
\midrule
\multirow{2}{*}{No failure}   & PPOeqic  & 58.4 & 7.45 & 0.13 & 22.6 & 1.20 & 20.3 & 1.2 & 7.0 \\
                           & eRFFKooP & 76.2 & 7.34 & 0.10 & 17.2 & 1.21 & 20.8 & 1.4 & 6.8 \\
\midrule
\multirow{2}{*}{RL failed} & PPOeqic  & 43.3 & 8.14 & 0.19 & 39.1 & 1.41 & 21.3 & 2.8 & 7.0 \\
                           & eRFFKooP & 36.1 & 7.54 & 0.21 & 45.0 & 1.46 & 22.0 & 1.8 & 6.4 \\
\midrule
\multirow{2}{*}{RR failed} & PPOeqic  & 46.0 & 9.54 & 0.21 & 41.9 & 1.38 & 22.2 & 2.6 & 7.4 \\
                           & eRFFKooP & 41.2 & 9.02 & 0.22 & 46.7 & 1.45 & 21.3 & 1.6 & 7.4 \\
\bottomrule
\end{tabular}
\end{table*}

In this section, we validate the performance of the trained \emph{motor failure} policies on the real Go2 robot. We train all motor failure policies with only left leg failures, such that deployed success on right leg failures is a direct result of the equivariance of the policy. \Cref{fig:diagram} compares the front left and front right leg failure performance traversing a step. Since the Koopman prediction is used only for the critic, which is not used at deployment, we expect comparable deployed performance for eRFFKooP and PPOeqic. We compare both methods on two terrains, a step terrain and a rocky terrain, under three conditions: no failure, a rear-left (RL) leg failure, and a rear-right (RR) leg failure. On the step terrain, which is more challenging, we report results in \Cref{tab:hardware}. Results show that eRFFKooP and PPOeqic perform comparably under failure at similar speeds ($\sim0.2$ m/s); PPOeqic achieves a CoT of 1.41/1.38 while eRFFKooP achieves 1.46/1.45 for RL/RR failures. This shows that the left and right failure results are nearly identical for both methods, meaning that the left failure-trained policy generalizes to the mirrored right failure. Both policies succeed in traversing rocky terrain without falling. Deployed results of eRFFKooP for both terrain types are shown in the accompanying video.

\section{Conclusion}
\label{sec:conclusion}
This paper presents eRFFKooP, an interpretable, efficient, and unified framework which accelerates policy learning via symmetry priors and Koopman model predictions. We derive finite-sample error bounds for Koopman estimation that show equivariance cannot worsen and can improve sample efficiency. Our results indicate that not only does eRFFKooP require about 11\% less training time than SKooP for \emph{stand dance}, but also reaches most reward thresholds in fewer iterations compared with equivariant baselines and achieves zero-shot transfer to mirrored tasks. Furthermore, the learned Koopman model is interpretable: modes are strictly symmetric or antisymmetric and decay more slowly than those learned by SKooP.

While we observe that eRFFKooP performs comparably to SKooP, we find that the equivariant lifted representation used by eRFF provides more significant benefits than the Koopman prediction, in terms of final returns and policy equivariance. Future work will investigate multi-step Koopman predictions and directly learning the actor with Koopman prediction.

{\appendices
\appendix[Proof of Theorem~\ref{th}]
{\subsection{Operator formulation of equivariant KRR}
\label{sec:eq-preliminaries}

We first derive the equivariant KRR estimator in the general Hilbert-valued setting. Throughout Section~IV and its proofs, Hilbert spaces are
real and separable, feature maps are measurable, and group
actions are jointly measurable. Let \(\mathbb G\) be compact, acting measurably on \(\mathcal X\) and
linearly and unitarily on a Hilbert space \(\mathcal Y\), and let \(k\)
be \(\mathbb G\)-shift-invariant with RKHS \(\mathcal F\) and feature map
\(\phi(x)=k(x,\cdot)\).

\begin{lemma}[Equivariant operator projection]
\label{lem:operator-equivariance}
For each \(g\in\mathbb G\), the group actions induce unitary
operators \(U_g:\mathcal F\to\mathcal F\) and
\(V_g:\mathcal Y\to\mathcal Y\), satisfying
\(U_g\phi(x)=\phi(\rho_{\cX}(g)x)\),
\(V_gy=\rho_{\mathcal Y}(g)y\), and
\((U_gf)(x)=f(\rho_{\cX}(g)^{-1}x)\).
For \(H\in\mathrm{HS}(\mathcal F,\mathcal Y)\), the function
\(h(x):=H\phi(x)\) is equivariant if and only if
\(HU_g=V_gH\) for all \(g\in\mathbb G\). Thus the equivariant operator subspace is
\[
\mathcal S:=
\{H\in\mathrm{HS}(\mathcal F,\mathcal Y):
HU_g=V_gH,\ \forall g\in \mathbb G\},
\]
and \(\Pi_{\mathrm{eq}}T:=\int_{\mathbb G} V_gTU_g^{-1}\,dg\)
is the orthogonal projection of
\(\mathrm{HS}(\mathcal F,\mathcal Y)\) onto \(\mathcal S\).
\end{lemma}

\begin{proof}
On the finite span of feature vectors define
\(U_g(\sum_i a_i\phi(x_i)):=\sum_i a_i\phi(\rho_{\cX}(g)x_i)\).
By \(\mathbb G\)-shift-invariance,
\begin{align*}
        \|U_g\sum_i a_i\phi(x_i)\|_{\mathcal F}^2
&= \sum_{i,j}a_i a_j k(x_i,x_j).
\end{align*}
Hence \(U_g\) extends by density to an isometry, with
\(U_g^{-1}=U_{g^{-1}}\) by the same construction for \(g^{-1}\).
Moreover, \((U_gf)(x)=\langle f,U_g^{-1}\phi(x)\rangle_{\mathcal F}
=f(\rho_{\cX}(g)^{-1}x)\).
The action \(V_g\) is unitary by assumption.
Since \(h(\rho_{\cX}(g)x)=HU_g\phi(x)\) and
\(g\cdot h(x)=V_gH\phi(x)\), density of the feature span
implies that \(h\) is equivariant if and only if
\(HU_g=V_gH\) for all \(g\in\mathbb  G\).

Furthermore, by Haar invariance, for every \(a\in\mathbb G\),
\[
V_a(\Pi_{\mathrm{eq}}T)U_a^{-1}
=
\int_{\mathbb G} V_{ag}TU_{ag}^{-1}\,dg
=
\Pi_{\mathrm{eq}}T,
\]
so \(\Pi_{\mathrm{eq}}T\in\mathcal S\), while
\(T\in\mathcal S\) implies \(\Pi_{\mathrm{eq}}T=T\).
Furthermore,
\[
\langle\Pi_{\mathrm{eq}}T,S\rangle_{\mathrm{HS}}
=
\int_{\mathbb G}
\langle T,V_g^{-1}SU_g\rangle_{\mathrm{HS}}\,dg
=
\langle T,\Pi_{\mathrm{eq}}S\rangle_{\mathrm{HS}}.
\]
Thus \(\Pi_{\mathrm{eq}}\) is the orthogonal projection onto
\(\mathcal S\).
\end{proof}

\begin{lemma}[Orbit-averaged equivariant ridge regression]
\label[lemma]{lem:eq-ridge-orbit-average}
Given data \((x_i,y_i)_{i=1}^n\), define
\[
\widehat R(H):=
\sum_{i=1}^n\int_{\mathbb G}
\|V_gy_i-HU_g\phi(x_i)\|_{\mathcal Y}^2\,dg
+\lambda\|H\|_{\mathrm{HS}}^2.
\]
Let \(\widehat\Sigma,\widehat\Gamma\) denote the empirical
operators of the orbit-augmented data,
\[
\begin{aligned}
\widehat\Sigma&:=\frac1n\sum_{i=1}^n\int_{\mathbb G}
(U_g\phi(x_i))\otimes(U_g\phi(x_i))\,dg,\\
\widehat\Gamma&:=\frac1n\sum_{i=1}^n\int_{\mathbb G}
(V_gy_i)\otimes(U_g\phi(x_i))\,dg,
\end{aligned}
\]
where \((a\otimes b)c:=\langle b,c\rangle a\) and \(\eta:=\lambda/n\).
Then, for every \(\lambda>0\),
\(\widehat H=\widehat\Gamma(\widehat\Sigma+\eta I)^{-1}\)
is the unique minimizer of \(\widehat R\). Moreover,
\(\widehat H\in\mathcal S\) and
\[
\widehat H
=
\operatorname*{arg\,min}_{H\in\mathcal S}
\sum_{i=1}^n
\|y_i-H\phi(x_i)\|_{\mathcal Y}^2
+
\lambda\|H\|_{\mathrm{HS}}^2.
\]
\end{lemma}
\begin{proof}
Expanding the square gives
\(\widehat R(H)=
n\langle H\widehat\Sigma,H\rangle_{\mathrm{HS}}
-2n\langle\widehat\Gamma,H\rangle_{\mathrm{HS}}
+\lambda\|H\|_{\mathrm{HS}}^2+\mathrm{const}\).
Since \(\widehat\Sigma+\eta I\succeq\eta I\),
completion of the square yields
\[
\widehat R(H)-\widehat R(\widehat H)
=
n\bigl\|(H-\widehat H)
(\widehat\Sigma+\eta I)^{1/2}\bigr\|_{\mathrm{HS}}^2,
\]
which proves uniqueness and the stated closed form.

By unitarity and Haar invariance,
\(\widehat R(V_{g_0}HU_{g_0}^{-1})=\widehat R(H)\)
for every \(g_0\in\mathbb G\). Uniqueness therefore gives
\(V_{g_0}\widehat HU_{g_0}^{-1}=\widehat H\), hence
\(\widehat H\in\mathcal S\).
For \(H\in\mathcal S\), equivariance and unitarity give
\(\|V_gy_i-HU_g\phi(x_i)\|_{\mathcal Y}
=\|y_i-H\phi(x_i)\|_{\mathcal Y}\).
Thus, both objectives coincide on \(\mathcal S\).
\end{proof}

\subsection{Finite-sample bound for equivariant KRR}
\label{sec:eq-finite-sample-bound}

Let \((x_i,y_i)_{i=1}^n\) be i.i.d., with input distribution
\(\nu\), and suppose \(h^*(x):=\mathbb E[y\mid x]=H\phi(x)\),
with \(H\in\mathcal S\).
Assume \(\|\phi(x)\|_{\mathcal F}\le\kappa\),
\(\|y\|_{\mathcal Y}\le L\), and
\(R:=\|H\|_{\mathrm{HS}}<\infty\).
Let \(\Sigma:=\mathbb E[\widehat\Sigma]\) and
\(\Gamma:=\mathbb E[\widehat\Gamma]\) denote the corresponding
population operators. By equivariance of \(H\) and
\(\mathbb E[y\mid x]=H\phi(x)\), we have \(\Gamma=H\Sigma\).
Let \(\Sigma_\eta:=\Sigma+\eta I\) and define
\(C_\eta:=\|\Sigma_\eta^{1/2}
(\widehat\Sigma+\eta I)^{-1/2}\|\),
\(D_\eta:=\|(\widehat\Gamma-H\widehat\Sigma)
\Sigma_\eta^{-1/2}\|_{\mathrm{HS}}\), and
\(B_\eta:=\|H\Sigma_\eta^{-1/2}\|_{\mathrm{HS}}\).
The equivalent operator form of the equivariant capacity is
\[
\mathcal N_{\mathrm{eq}}(\eta)
=
\mathbb E\left\|
\Pi_{\mathrm{eq}}\!\left(
y\otimes\Sigma_\eta^{-1/2}\phi
\right)\right\|_{\mathrm{HS}}^2.
\]

\begin{lemma}[\(L^2\) error and regularization bias]
\label{lem:l2-error-decomposition}
For every \(\eta>0\), the estimator
\(\widehat h^{\mathrm{eq}}(x):=\widehat H\phi(x)\)
satisfies
\[
\|\widehat h^{\mathrm{eq}}-h^*\|_{L^2(\nu)}
\le
C_\eta^2(D_\eta+\eta B_\eta),
\qquad
\eta B_\eta\le R\sqrt{\eta}.
\]
\end{lemma}
\begin{proof}
Since \(\widehat H,H\in\mathcal S\), orbit averaging gives
\(\|\widehat h^{\mathrm{eq}}-h^*\|_{L^2(\nu)}
=\|(\widehat H-H)\Sigma^{1/2}\|_{\mathrm{HS}}\).
Using Lemma~\ref{lem:eq-ridge-orbit-average},
\[
\widehat H-H
=
(\widehat\Gamma-H\widehat\Sigma-\eta H)
(\widehat\Sigma+\eta I)^{-1}.
\]
Inserting \(\Sigma_\eta^{\pm1/2}\) and using
\(\|\Sigma_\eta^{-1/2}\Sigma^{1/2}\|\le1\) and
\(\|\Sigma_\eta^{1/2}(\widehat\Sigma+\eta I)^{-1}
\Sigma_\eta^{1/2}\|=C_\eta^2\)
gives the first claim. Since
\(\Sigma_\eta\succeq\eta I\), we have
\(B_\eta\le R\eta^{-1/2}\), proving the second claim.
\end{proof}

\begin{lemma}[Covariance conditioning]
\label{lem:covariance-conditioning}
For \(\delta\in(0,1/2]\), if
\(\eta\ge\frac{18\kappa^2}{n}\log\frac{n}{\delta}\),
then \(C_\eta\le\sqrt2\) with probability at least \(1-\delta\).
\end{lemma}
\begin{proof}
Set \(C(x):=\int_{\mathbb G}
(U_g\phi(x))\otimes(U_g\phi(x))\,dg\).
Then \(\Sigma=\mathbb EC(x)\) and
\(\widehat\Sigma=n^{-1}\sum_{i=1}^n C(x_i)\),
with \(\|U_g\phi(x)\|_{\mathcal F}\le\kappa\)
by unitarity. Hence, by \cite[Prop.~44]{brogat2024learning}
and taking adjoints, \(C_\eta\le\sqrt2\).
\end{proof}
\begin{lemma}[Orbit-averaged residual concentration]
\label{lem:eq-fluctuation-concentration}
For any \(\eta>0\) and \(\delta\in(0,1)\), with probability at
least \(1-\delta\),
\[
D_\eta
\le
c\left(
L\kappa\eta^{-1/2}\frac{\log(2/\delta)}{n}
+
\sqrt{
\mathcal N_{\mathrm{eq}}(\eta)
\frac{\log(2/\delta)}{n}
}
\right),
\]
where \(c>0\) is a numerical constant.
\end{lemma}
\begin{proof}
Let \(\varepsilon:=y-H\phi\).
By Haar invariance, \(U_a\Sigma U_a^{-1}=\Sigma\),
so \(\Sigma_\eta^{-1/2}\) commutes with every \(U_g\).
Define \(\xi_\eta(x,y):=\Pi_{\mathrm{eq}}
(\varepsilon\otimes\Sigma_\eta^{-1/2}\phi(x))\).
Using \(HU_g=V_gH\), we obtain
\[
(\widehat\Gamma-H\widehat\Sigma)\Sigma_\eta^{-1/2}
=\frac1n\sum_{i=1}^n\xi_\eta(x_i,y_i).
\]
Since \(\mathbb E[\varepsilon\mid x]=0\), we have
\(\mathbb E\xi_\eta=0\). Define
\(Z_\eta:=\Pi_{\mathrm{eq}}
(y\otimes\Sigma_\eta^{-1/2}\phi(x))\).
Then \(\xi_\eta=Z_\eta-\mathbb E[Z_\eta\mid x]\),
and hence \(\mathbb E\|\xi_\eta\|_{\mathrm{HS}}^2
\le\mathbb E\|Z_\eta\|_{\mathrm{HS}}^2
=\mathcal N_{\mathrm{eq}}(\eta)\).
Moreover, \(\|\varepsilon\|_{\mathcal Y}\le 2L\),
and contractivity of \(\Pi_{\mathrm{eq}}\) gives
\(\|\xi_\eta\|_{\mathrm{HS}}\le2L\kappa\eta^{-1/2}\).
The Hilbert-space Bernstein bound
\cite[Prop.~41]{brogat2024learning} yields the result.
\end{proof}

\begin{theorem}[Finite-sample bound for equivariant KRR]
\label{thm:eq-finite-sample-bound}
Fix \(\delta\in(0,1)\). Suppose that, for some constants \(Q>0\) and \(\alpha\in(0,1]\),
\(\mathcal N_{\mathrm{eq}}(\eta)\le Q\eta^{-\alpha}\)
for all \(\eta\in(0,1]\).
There exists \(c>0\), depending only on \(\kappa,L,R\), such
that for every \(\eta\in(0,1]\) satisfying
\(\eta\ge\frac{18\kappa^2}{n}\log\frac{2n}{\delta}\),
with probability at least \(1-\delta\),
\[
\begin{aligned}
\|\widehat h^{\mathrm{eq}}-h^*\|_{L^2(\nu)}
\le c\bigg(
&\frac{\log(4/\delta)}{n\sqrt\eta}
+\sqrt{\frac{Q\log(4/\delta)}{n\eta^\alpha}}
+\sqrt\eta
\bigg).
\end{aligned}
\]
Consequently, for sufficiently large \(n\), choosing
\(\eta\asymp
\left(Q\,\frac{\log(4n/\delta)}{n}\right)^{1/(1+\alpha)}\)
gives
\[
\|\widehat h^{\mathrm{eq}}-h^*\|_{L^2(\nu)}
\lesssim
\left(
Q\,\frac{\log(4n/\delta)}{n}
\right)^{1/[2(1+\alpha)]}.
\]
\end{theorem}
\begin{proof}
Apply Lemmas~\ref{lem:covariance-conditioning} and
\ref{lem:eq-fluctuation-concentration} with confidence \(\delta/2\).
By a union bound, both estimates hold with probability at least
\(1-\delta\). On this event,
Lemma~\ref{lem:l2-error-decomposition} gives
\(\|\widehat h^{\mathrm{eq}}-h^*\|_{L^2(\nu)}
\le 2(D_\eta+\eta B_\eta)\).
Substituting the residual and bias bounds and using
\(\mathcal N_{\mathrm{eq}}(\eta)\le Q\eta^{-\alpha}\)
proves the first claim after absorbing \(L,\kappa,R\) into \(c\).
The stated choice of \(\eta\) balances the capacity and
regularization terms up to logarithmic factors. Since \(\alpha>0\), it satisfies the
covariance-conditioning requirement for sufficiently large \(n\),
while the remaining Bernstein term is of no larger order.
\end{proof}

\subsection{Controlled Koopman specialization}
\label{sec:koopman-specialization}

\begin{proof}[Proof of Theorem~\ref{th}] Without loss of generality, take \(\mathcal H\) to be the
closed linear span of the lifted states \(\psi(x)\).
For the joint feature map \((x,u)\mapsto(\psi(x),u)\), define
\[
k\bigl((x,u),(x',u')\bigr)
:=
\langle\psi(x),\psi(x')\rangle_{\mathcal H}
+
\langle u,u'\rangle_{\mathcal U},
\]
and let $\mathcal H_\phi$ be the RKHS of $k$, identified
with the closed span of $(\psi(x),u)$ in $\mathcal H\oplus\mathcal U$.
Apply Theorem~\ref{thm:eq-finite-sample-bound} with
\(\mathcal F=\mathcal H_\phi\), \(\mathcal Y=\mathcal H\),
\(\phi(x,u):=k_{(x,u)}\), and \(y:=\psi(x^+)\).
By equivariance of \(\psi\), unitarity of
\(\rho_{\mathcal H}(g)\), and norm preservation of
the linear action \(\rho_{\mathcal U}(g)\),
\(k\) is \(\mathbb G\)-shift-invariant. The corresponding unitary actions are
\(U_g k_{(x,u)}=k_{(\rho_{\mathcal X}(g)x,\rho_{\mathcal U}(g)u)}\) and
\(V_g:=\rho_{\mathcal H}(g)\), so that
\(U_g\phi(x,u)=\phi(\rho_{\mathcal X}(g)x,\rho_{\mathcal U}(g)u)\). Since \(\mathcal H_\phi\) is invariant under the joint action,
restricting an equivariant operator
\(W:\mathcal H\oplus\mathcal U\to\mathcal H\)
to \(\mathcal H_\phi\) preserves equivariance and cannot
increase its Hilbert--Schmidt norm, while extension by zero
preserves both. Hence, by uniqueness of the minimizer in
Lemma~\ref{lem:eq-ridge-orbit-average},
\(\widehat{\mathcal K}_{\mathrm c}|_{\mathcal H_\phi}=\widehat H\).

Let \(h^*(x,u):=\int_{\mathcal X}\psi(z)\,P(dz\mid x,u)\).
Symmetry of the transition law implies
\[
\begin{aligned}
h^*(\rho_{\mathcal X}(g)x,\rho_{\mathcal U}(g)u)
&=\int_{\mathcal X}\psi(\rho_{\mathcal X}(g)z)\,P(dz\mid x,u)\\
&=V_g\,h^*(x,u),
\end{aligned}
\]
hence the conditional-mean target is equivariant. By the controlled
Koopman model in \eqref{eq:koopman_ctrl_affine},
\(\mathbb E[\psi(x^+)\mid x,u]=\mathcal K\phi(x,u)\), with
\(\mathcal K\in\mathrm{HS}(\mathcal H_\phi,\mathcal H)\),
so \(\mathcal K\in\mathcal S\) by Lemma~\ref{lem:operator-equivariance}.
Boundedness of the features and controls gives the required bounds
on \(\phi\) and \(y\). The covariance and equivariant capacity
coincide with those in Theorem~\ref{th}, so
\(\mathcal N_{\mathrm{eq}}(\eta)\le Q\eta^{-\alpha}\).
Therefore Theorem~\ref{thm:eq-finite-sample-bound} applies.
Since \(\widehat h^{\mathrm{eq}}(x,u)
=\widehat{\mathcal K}_{\mathrm c}\phi(x,u)\) and
\(h^*(x,u)=\mathcal K\phi(x,u)\), with the choice of \(\lambda\)
stated in Theorem~\ref{th}, we indeed obtain
\[
\begin{aligned}
\|\widehat h^{\mathrm{eq}}-h^*\|_{L^2(\nu)}
&=\left(
\mathbb E
\|(\widehat{\mathcal K}_{\mathrm c}-\mathcal K)\phi(x,u)\|_{\mathcal H}^2
\right)^{1/2}\\
&\lesssim
\left(
Q\,\frac{\log(4n/\delta)}{n}
\right)^{1/[2(1+\alpha)]}.
\end{aligned}
\]
\end{proof}

\subsection{Examples of Equivariant Capacity}
\label{sec:eq-capacity-examples}

We give examples in which
\(\mathcal N_{\mathrm{eq}}(\eta)\) can be characterized explicitly.

\begin{example}[\(\mathbb C_2\) reflection]\label{ex:app-reflection}Let \(\mathbb G=\{1,-1\}\) act on \(\mathcal X=\mathbb T\) by
\(x\mapsto gx\), with a \(\mathbb G\)-invariant input distribution.
Let \(\mathcal Y=\mathbb R^2\) and
\(V_{-1}=\operatorname{diag}(-1,1)\), so equivariance requires
the first output component to be odd and the second even.
Let \(P_-\) and \(P_+\) be the odd and even RKHS projections
and write \(\Sigma_\eta=\Sigma+\eta I\).
Since \(\Sigma\) commutes with
the reflection action,
\(
\mathcal N_{\mathrm{eq}}(\eta)
=
\mathbb E\!\left[
y_1^2\|P_-\Sigma_\eta^{-1/2}k_x\|_{\mathcal F}^2
+
y_2^2\|P_+\Sigma_\eta^{-1/2}k_x\|_{\mathcal F}^2
\right].
\)
Hence, if \(|y_1|,|y_2|\le B\) almost surely,
\(
\mathcal N_{\mathrm{eq}}(\eta)
\le
B^2\mathbb E\|\Sigma_\eta^{-1/2}k_x\|_{\mathcal F}^2
=
B^2\mathcal N(\eta).
\)
For comparison, the corresponding bounded-output estimate without
the equivariance constraint is
\(\mathcal N_{\mathrm{vec}}(\eta)\le2B^2\mathcal N(\eta)\).
\end{example}

\begin{example}[Invariant Sobolev setting]\label{ex:app-sobolev}
Let \(M\) be a smooth connected compact Riemannian manifold without
boundary, and let a compact Lie group \(\mathbb G\) act freely, smoothly,
and isometrically on \(M\). Assume that the input distribution is
the normalized Riemannian volume measure. Then the quotient \(M/\mathbb G\)
is a smooth manifold of dimension
\(d_{\mathrm{quot}}:=\dim(M/\mathbb G)=\dim(M)-\dim(\mathbb G)\).
For the invariant Sobolev RKHS of smoothness $s > \dim(M)/2$, the spectral estimates of
\cite{tahmasebi2023exact} give
\(\mathcal N_{\mathrm{inv}}(\eta)
\lesssim\eta^{-d_{\mathrm{quot}}/(2s)}\).
Thus the capacity assumption of
Theorem~\ref{thm:eq-finite-sample-bound} holds with
\(\alpha=d_{\mathrm{quot}}/(2s)\), and
\(
\|\widehat h^{\mathrm{inv}}-h^*\|_{L^2(\nu)}
\lesssim
\left(
\frac{\log(4n/\delta)}{n}
\right)^{s/(2s+d_{\mathrm{quot}})}.
\)
Hence invariance improves the learning rate by replacing the ambient
dimension \(\dim(M)\) with the quotient dimension
\(d_{\mathrm{quot}}\). For finite groups, \(\dim(\mathbb G)=0\), so
\(d_{\mathrm{quot}}=\dim(M)\) and the capacity exponent is unchanged.
\end{example}}
}

\ifanonymous\else
\section*{Acknowledgment}

We would like to thank Dr. Daniel Ordo\~nez Apraez and Prof. Massimiliano Pontil for helpful discussions on equivariant Koopman models. We also thank Prof. Raffaello \mbox{Camoriano} for his input on these models' applications to RL.
\fi

\bibliographystyle{IEEEtran}
\bibliography{bib}

\vfill

\end{document}